\documentclass[letterpaper,10pt,conference]{ieeeconf}

\IEEEoverridecommandlockouts
\ifdefined\pdfminorversion\pdfminorversion=7\fi
\ifdefined\pdfobjcompresslevel\pdfobjcompresslevel=0\fi

\usepackage{amsmath,amssymb,amsfonts}
\usepackage{graphicx}
\graphicspath{{figures/}{figures/assets/}}
\usepackage{booktabs}
\usepackage{multirow}
\usepackage{array}
\usepackage[section]{placeins}
\usepackage{balance}
\usepackage{float}

\usepackage{microtype}

\newcommand{\SystemName}{NavDATA}

\title{\LARGE \bf \SystemName{}: Dynamic-Aware Trajectory Augmentation \\
from Action-Free RGB Videos for Navigation Learning}

\author{%
  \authorblockN{Jiayi Zeng, Hao Su, Bingran Chen, Yuehao Huang, Kai Tang,\\
    Zonghui Hua, Xiaoman Wang, Yong Liu, and Jiajun Lv\textsuperscript{*}}%
  \authorblockA{\textit{Zhejiang University}}%
  \thanks{\textsuperscript{*}Corresponding author: Jiajun Lv.}%
}

\usepackage{tabularx}
\newcolumntype{Y}{>{\raggedright\arraybackslash}X}

\usepackage{cite}
\usepackage{xcolor}
\usepackage{nicematrix}
\usepackage{multirow}
\usepackage{booktabs}
\usepackage{caption}
\definecolor{CitationGreen}{HTML}{00FF00}
\definecolor{CrossRefRed}{HTML}{FF0000}
\definecolor{URLBlue}{HTML}{245A8D}
\makeatletter
\let\NAT@parse\undefined
\makeatother
\usepackage[
    colorlinks=true,
    citecolor=CitationGreen,
    linkcolor=CrossRefRed,
    urlcolor=URLBlue
]{hyperref}

\hypersetup{pdftitle={NavDATA: Dynamic-Aware Trajectory Augmentation from Action-Free RGB Videos for Navigation Learning},
  pdfauthor={Jiayi Zeng, Hao Su, Bingran Chen, Yuehao Huang, Kai Tang, Zonghui Hua, Xiaoman Wang, Yong Liu, Jiajun Lv}}

\begin{document}
\raggedbottom
\setlength{\textfloatsep}{10pt plus 2pt minus 2pt}
\setlength{\dbltextfloatsep}{10pt plus 2pt minus 2pt}

\maketitle
\thispagestyle{empty}
\pagestyle{empty}

\begin{abstract}
  Learning to navigate in dynamic environments requires diverse scenes and interactions, which are captured at scale in the vast collections of RGB videos available on the Internet. However, the recorded camera trajectories reflect human motion that may not satisfy the target robot’s kinematics, while providing only a single demonstrated path through each scene and leaving alternative navigation behaviors unexplored.
We introduce \SystemName{}, a framework that learns a dynamic-aware navigation policy from large-scale RGB videos using diverse, kinematically feasible trajectories generated by a geometry-based planner that accounts for future obstacle motion.
\SystemName{} reconstructs metric geometry and estimates obstacle motion from video history to build a spatiotemporal occupancy map, enabling the planner to generate trajectories for multiple goals and initial velocities while maintaining collision avoidance in dynamic scenes.
The generated large and diverse set of time-indexed trajectories provides rich data for causal visual policy training, without requiring the reconstructed map or offline geometry planner at deployment.
\SystemName{} converts 31.41 hours of RGB video spanning diverse locations, weather, lighting conditions, and pedestrian interactions into 1.376 million goal-conditioned trajectories.
Evaluation in NVIDIA Isaac Sim with the Nova Carter wheeled robot and Unitree Go2 quadruped demonstrates improved trajectory safety with comparable goal progress, while zero-shot real-world experiments on an AgileX wheeled robot evaluate how effectively the trained policy anticipates pedestrian motion and navigates dynamic environments.
Project website: https://navdata.pages.dev/.

\end{abstract}

\begin{figure}[!t]
    \centering
    \includegraphics[width=0.92\columnwidth]{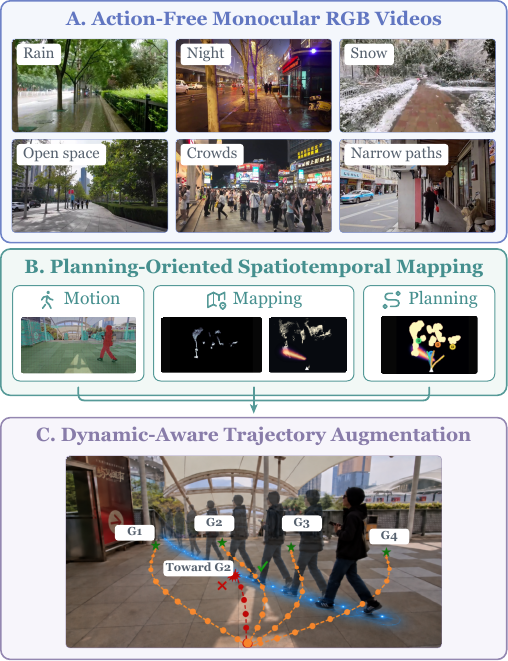}
    \caption{\textbf{From RGB videos to dynamic-aware trajectories.} \textbf{(A)} Diverse action-free videos from Internet. \textbf{(B)} Video-derived motion and geometry support spatiotemporal mapping for predictive planning. \textbf{(C)} \SystemName{} generates trajectories toward different goals (orange) that account for future pedestrian motion, avoiding the collision encountered by spatial-only planning (red). Semi-transparent silhouettes indicate successive pedestrian positions. Trajectories in (C) are schematic. }
    \label{fig:teaser}
\end{figure}

\begingroup
\let\FloatBarrier\relax
\section{INTRODUCTION}
\label{sec:introduction}

Outdoor mobile robots support applications such as delivery, inspection, and environmental monitoring~\cite{liu2025citywalker,staniaszek2024autoinspect,richter2026volcanic}, where safe navigation around pedestrians and other dynamic obstacles requires reasoning about both scene layout and obstacle motion. Learning to navigate in complex environments requires large amounts of high-quality, diverse training data~\cite{shah2023gnm,karnan2022scand}. However, collecting robot demonstrations is costly, while reproducing diverse real-world scenes and dynamic interactions in simulation is challenging. In contrast, action-free RGB videos are widely available from online collections and everyday recordings, offering diverse scenes and dynamic interactions without dedicated robot demonstration collection. If these videos can be converted into trajectory supervision without accompanying geometric maps or action annotations, it could provide a scalable source of training data for navigation policies.

Existing approaches expand navigation supervision by recovering recorded motion or planning additional trajectories. However, motion-derived labels remain tied to observed behavior~\cite{liu2025citywalker}, while planning-based supervision may rely on privileged geometric maps~\cite{inglin2026limo} or focus on spatial feasibility~\cite{seneviratne2026vega}.
In dynamic scenes, trajectory feasibility depends on both where the robot moves and when it arrives. A currently free region may become occupied before robot arrival, whereas a currently occupied region may become traversable as pedestrians move away. Video sequences implicitly encode obstacle motion over time, providing temporal cues for generating trajectories that account for future changes in free space. However, recovering motion estimates from monocular RGB video and forecasting obstacle occupancy at expected arrival times for trajectory planning remain challenging.

We introduce \textbf{\SystemName{}}, a framework that converts large collections of action-free RGB videos into dynamic-aware trajectory supervision for navigation learning.
\SystemName{} constructs a planning-oriented spatiotemporal map that combines static geometry with predicted dynamic occupancy, enabling goal-conditioned planning that balances collision avoidance and efficient goal progress.
With the generated trajectories as privileged supervision, we train a causal visual navigation policy through imitation learning, leveraging large-scale video data to learn how to anticipate and avoid moving obstacles, as illustrated in Fig.~\ref{fig:teaser}.
We evaluate \SystemName{} in simulation and real-world experiments, examining the safety and efficiency of generated trajectories, the effect of data scale on policy learning, and navigation performance around moving pedestrians.

Our main contributions are as follows:
\begin{itemize}
    \item We develop a data engine that combines planning-oriented spatiotemporal mapping with a geometric planner that accommodates robot-specific kinematics and evaluates trajectory risk in dynamic environments, generating large-scale navigation training data from monocular RGB videos.
    \item We design a causal visual navigation policy that integrates RGB history through spatiotemporal attention to reason about obstacle motion and learns to jointly predict future poses and speeds through imitation learning from generated trajectories.
    \item We conduct extensive experiments on trajectories generated from 31.41 hours of RGB video spanning diverse environments, weather, lighting, and dynamics. Experiments in NVIDIA Isaac Sim with the Nova Carter wheeled robot and Unitree Go2 quadruped validate trajectory generation for safe and efficient navigation. Zero-shot real-world experiments on an AgileX UMR further demonstrate that the learned policy navigates around moving pedestrians and achieves higher success rates in crossing scenarios.
\end{itemize}

\endgroup
\section{RELATED WORK}
\label{sec:related_work}

\subsection{Video-derived navigation supervision}
Video-derived supervision ranges from recovering observed motion to generating
new trajectory targets. CityWalker~\cite{liu2025citywalker} extracts pseudo-actions from video using
visual odometry, while LeLaN~\cite{hirose2025lelan} uses foundation models
to generate language and action annotations for navigation. As a complementary simulation-based approach, GN0~\cite{li2026gn0} supports navigation data generation through a 3DGS-based simulation platform.
Planning-based approaches generate additional goal-conditioned labels:
LiMo~\cite{inglin2026limo} supplements robot demonstrations with MPPI trajectories planned on
accurate elevation maps, whereas VEGA~\cite{seneviratne2026vega} reconstructs local
geometry from monocular video and uses a visibility-aware ESDF to generate
MPPI trajectory supervision.
\SystemName{} uses diverse action-free RGB videos from online sources to generate
navigation supervision without robot action annotations or accompanying
geometric maps. It generates trajectories for multiple goals and independently
specified initial velocities, extending supervision beyond the recorded camera
motion used by CityWalker and avoiding the robot demonstrations and accurate
elevation maps used by LiMo.

\subsection{Predictive and anticipatory navigation}
Predicting pedestrian motion allows navigation decisions to account for potential
conflicts before they occur. SPAN~\cite{zhi2020span} incorporates probabilistic pedestrian
forecasts into collision-aware control, while Liu et al.~\cite{liu2023intention}
integrate multi-step predictions into a navigation policy.
SACSoN~\cite{hirose2024sacson} learns from robot--human interaction data to anticipate and reduce
disturbances to pedestrian motion.
These approaches use prediction to shape navigation behavior. Such prediction
also matters when generating trajectory supervision: spatial feasibility alone
does not determine whether a trajectory remains traversable as the scene evolves.
The local ESDF supervision in VEGA~\cite{seneviratne2026vega}, for example, does not explicitly model dynamic
obstacle motion. \SystemName{} brings anticipatory reasoning
into supervision generation by evaluating candidate trajectories against
video-derived occupancy forecasts at their corresponding arrival times. The
resulting labels account for future  interactions.

\subsection{Egocentric future modeling for navigation}
Future modeling supports navigation through predictions of observations
and motion patterns. Navigation World Models~\cite{bar2025nwm},
NavWAM~\cite{azuma2026navwam}, and WNM-3D~\cite{huang2026wnm} model future observations to support planning
and action generation, while EgoMoD~\cite{catalano2026egomod} predicts aggregate motion statistics over a future time
window, including frequency and dominant direction. These predictions describe how a scene
may evolve, but evaluating a robot's passage requires relating that evolution
to its position and arrival time. \SystemName{} makes this relation explicit through
metric, time-indexed obstacle occupancy, allowing trajectories to
be assessed against predicted obstacles at matching future positions and times.

\begin{figure*}[!t]
\centering
\includegraphics[width=0.95\textwidth,trim={27bp 53bp 232bp 52bp},clip]{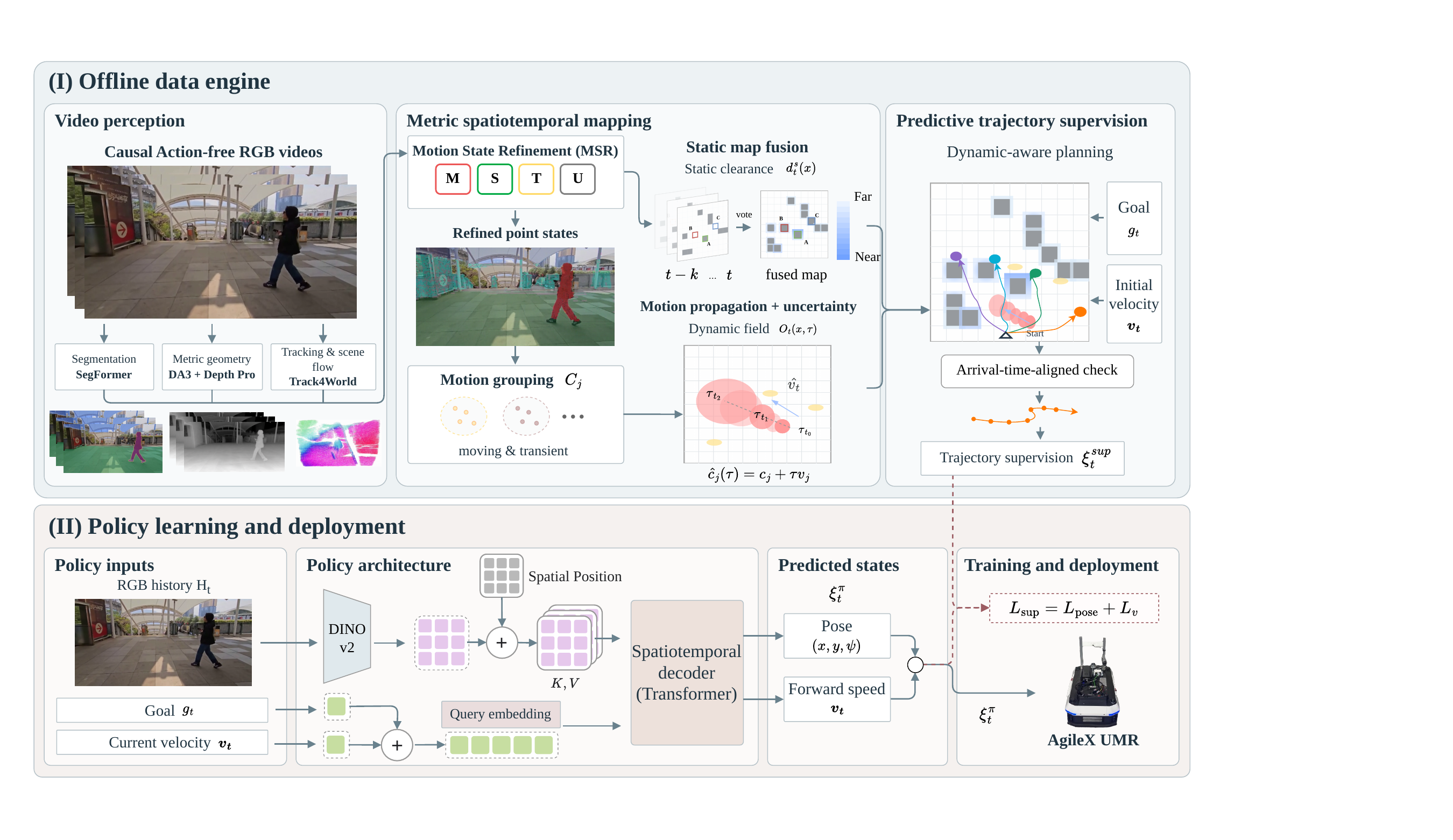}
\caption{\textbf{Overview of \SystemName{}.} \textbf{(I) Offline data engine:} Geometry and motion recovered from action-free RGB videos are integrated into a metric spatiotemporal map. Planning jointly optimizes route and speed against predicted occupancy at robot arrival times, generating trajectory supervision for different goals and initial velocities. \textbf{(II) Policy learning and deployment:} The generated trajectories train a visual policy to predict time-indexed poses and forward speeds from causal RGB history, a goal, and current robot velocity. The policy supports onboard navigation without the offline data engine.}
\label{fig:method}
\end{figure*}

\begingroup
\let\FloatBarrier\relax
\section{PROBLEM FORMULATION}
\label{sec:problem}

We investigate how to exploit large and diverse collections of raw RGB videos from the Internet to generate safety-aware trajectory supervision without robot action annotations or accurate scene maps, and thereby train a visual navigation policy directly from RGB observations.

Given a causal RGB history $\mathcal H_t=\{I_{t-L},\ldots,I_t\}$ from an action-free video, a relative goal $\mathbf g_t$, and an independently specified initial robot velocity $\mathbf v_t$, we seek to generate a dynamically feasible supervision trajectory
$\xi_t^{\mathrm{sup}}=\{s_{t,k}\}_{k=0}^{N-1}$, where $s_{t,k}=(x_{t,k},y_{t,k},\psi_{t,k},v_{t,k})$.
Each state $s_{t,k}$ specifies the robot's planar position, heading, and forward speed at time $t+k\Delta t$, where $\Delta t$ is the sampling interval. Position and heading are expressed in the robot-local frame at $t$. The trajectory must remain clear of static structure and time-varying obstacle occupancy at the corresponding arrival times.

Repeating this process for multiple goals and motion conditions turns each video observation into a set of navigation targets that is not restricted to the recorded camera path. These targets define a dataset $\mathcal D=\{(\mathcal H_t,\mathbf g_t,\mathbf v_t,\xi_t^{\mathrm{sup}})\}$ used to train a visual policy $\pi_\theta$ such that $\xi_t^\pi=\pi_\theta(\mathcal H_t,\mathbf g_t,\mathbf v_t)$ predicts the same time-indexed future states from RGB observations, conditioned on the goal and the robot's current velocity $\mathbf v_t$ at time $t$. The offline geometry, motion estimator, occupancy map, and planner are unavailable at deployment.

\section{METHOD}
\label{sec:method}
As illustrated in Fig.~\ref{fig:method}, \SystemName{} comprises spatiotemporal occupancy estimation, predictive trajectory optimization, and policy imitation learning. Visual foundation models provide metric geometry and scene-flow estimation, which support static-map fusion and uncertainty-aware dynamic occupancy forecasting (Sec.~\ref{sec:mapping}). Dynamic-MPPI jointly optimizes trajectory geometry and traversal speed under kinematic constraints, evaluating collision risk against predicted occupancy at corresponding arrival times (Sec.~\ref{sec:MPPI}). The visual navigation policy with a spatiotemporal decoder learns from the generated trajectories to predict future poses and forward speed conditioned on RGB history, a navigation goal, and current robot velocity (Sec.~\ref{sec:policy_learning}).

\subsection{Planning-Oriented Metric Spatiotemporal Mapping}
\label{sec:mapping}

Given a causal RGB history $\mathcal H_t$ up to time $t$, our goal is to construct a planning-oriented metric spatiotemporal occupancy map. Because future video frames are tied to the recorded camera motion, they cannot represent observations under alternative policy rollouts; the data engine therefore estimates dynamic-region velocities and uncertainties from $\mathcal H_t$ and extrapolates occupancy forward in time. Rather than pursuing high-resolution scene reconstruction, we construct a spatiotemporal map that preserves planning-critical static geometry and represents dynamic objects as uncertainty-aware, time-varying occupancy, enabling safe yet efficient trajectory generation.

\subsubsection{Metric Geometry and Scene Flow}
We use DA3~\cite{lin2025da3} to recover spatially consistent geometry and camera poses from multiple video frames. Using DA3 as geometry backbone, Track4World~\cite{lu2026track4world} estimates dense 2D flow and 3D scene flow between arbitrary frame pairs and fuses them into world-centric point tracks. Depth Pro~\cite{bochkovskii2024depthpro} provides a metric-depth reference for scale recovery. This combination yields metrically scaled point histories and aligned scene flow.

\subsubsection{Motion Refinement with Semantics}
Constructing static and dynamic occupancy using reconstructed scene flow and camera poses presents two challenges. First, imperfect separation of camera ego-motion from scene flow can result in nonzero velocities for static background points. Second, inconsistent pointwise scene flow complicates regional velocity and uncertainty estimation.

First, we identify background points using SegFormer~\cite{xie2021segformer} and use them to correct shared motion drift in the point tracks. The corrected tracks yield point velocities and cross-frame uncertainty. \emph{Motion State Refinement} (MSR) combines temporal velocity checks on Track4World tracks with multi-frame semantic checks from SegFormer to assign each point $i$ a state:
\begin{equation}
\ell_i=\begin{cases}
\mathrm{M}, & \mathrm{Sem}_i^{\mathrm M}\land\mathrm{Vel}_i^{\mathrm M},\\
\mathrm{T}, & \mathrm{Sem}_i^{\mathrm M}\land\neg\mathrm{Vel}_i^{\mathrm M},\\
\mathrm{S}, & \mathrm{Sem}_i^{\mathrm S}\land\mathrm{Vel}_i^{\mathrm S},\\
\mathrm{U}, & \text{otherwise}.
\end{cases}
\label{eq:motion_state_assignment}
\end{equation}
Here, $\mathrm{Sem}_i^X$ and $\mathrm{Vel}_i^X$ indicate that multi-frame semantic and temporal velocity checks support state $X\in\{\mathrm M,\mathrm S\}$, respectively; $\mathrm{Vel}_i^{\mathrm S}$ confirms absence of motion. M, T, S, and U denote moving, transient, static, and unknown states.

\subsubsection{Static and Dynamic Occupancy Construction}

After ground-plane fitting and height filtering, we use the refined motion states to construct a persistent static occupancy map and a time-varying dynamic-aware occupancy map. Static points support persistent-map fusion, while moving candidates require regional confirmation before propagation. Transient observations and rejected moving candidates retain short-term occupancy risk in the dynamic map, whereas unknown observations are excluded from both static and dynamic map construction.
The static map fuses pose-aligned occupancy and observed free space over time using age-weighted voting, excluding dynamic points.

In the dynamic map, to convert point-level motion states into a coherent spatial representation for extrapolation and reduce fragmentation caused by gaps in point observations, we group spatially adjacent points with compatible motion into components $\mathcal C_j$ and robustly estimate their shared velocities and uncertainties. For each confirmed component $\mathcal C_j$, we extrapolate its center $\mathbf c_j$ using its estimated velocity $\mathbf v_j$ under a short-horizon constant-velocity model:
\begin{equation}
\widehat{\mathbf c}_j(\tau)=\mathbf c_j+\tau\mathbf v_j,
\label{eq:region_forecast}
\end{equation}
where $\tau\geq0$ is the future time offset. We translate each component's occupied region accordingly and broaden it to account for position and motion uncertainty. These forecasts are combined with transient and retained occupancy risk to form the dynamic map $O_t(\mathbf x,\tau)$.

The two outputs form a unified map in the same metric coordinate system over prediction horizon $T$,
\begin{equation}
\mathcal M_t=\left(d_t^s(\cdot),\{O_t(\cdot,\tau)\}_{\tau\in[0,T]}\right).
\label{eq:scene_representation}
\end{equation}
At each candidate position $\mathbf x\in\mathbb R^2$, planning checks static clearance $d_t^s(\mathbf x)$ together with dynamic risk $O_t(\mathbf x,\tau)$ at the matching future time.

\subsection{Trajectory Planning under Dynamic Occupancy}
\label{sec:MPPI}
A region that is free now may be occupied when the robot passes through it. We therefore evaluate candidate trajectories against occupancy at each arrival time, and jointly optimize route and speed under kinematic and control constraints, as illustrated in Fig.~\ref{fig:arrival_time_supervision}.

\begin{figure}[!t]
    \centering
    \includegraphics[page=1,width=0.49\linewidth,trim={0bp 85bp 0bp 10bp},clip]{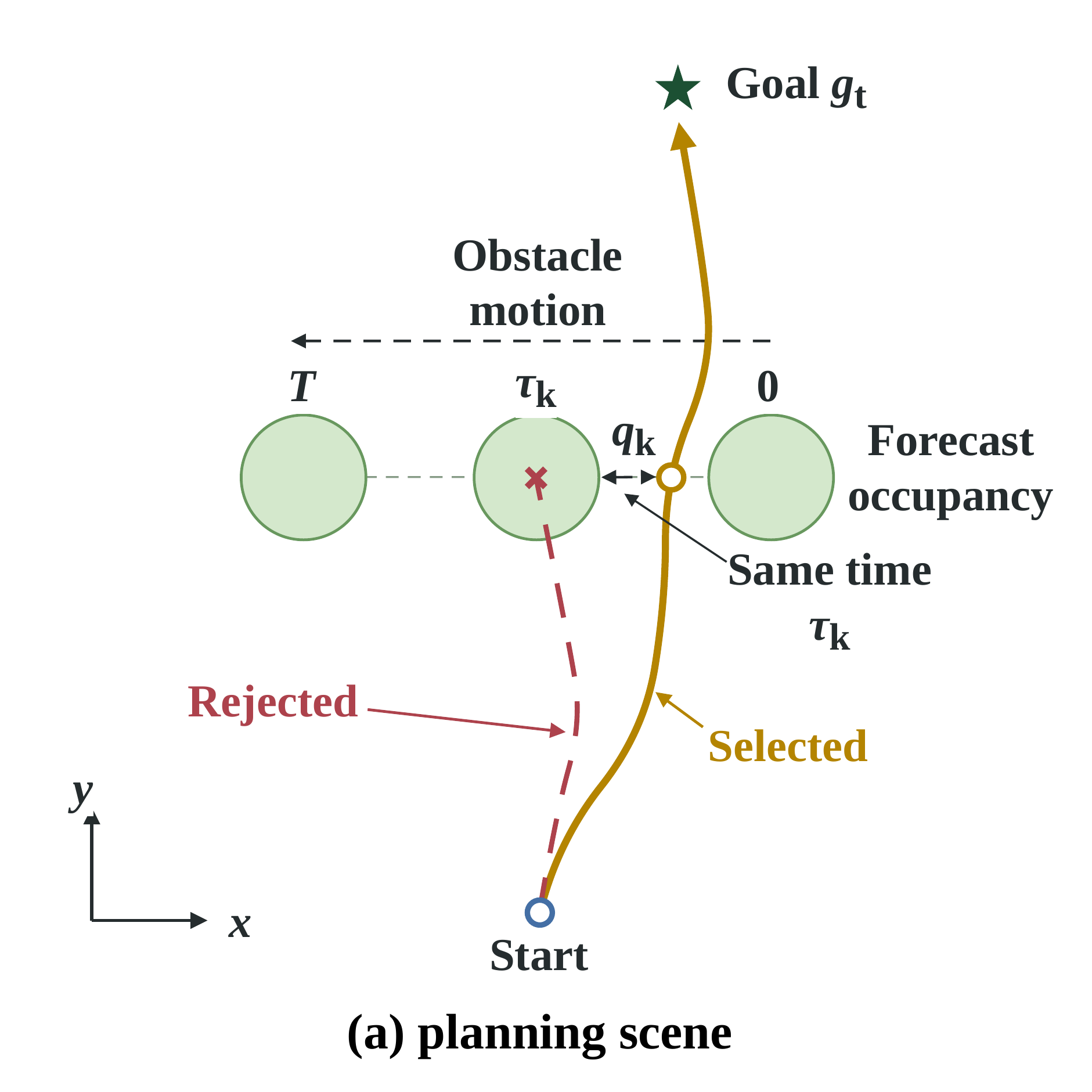}\hfill
    \includegraphics[page=2,width=0.49\linewidth,trim={0bp 85bp 0bp 10bp},clip]{arrival_time_supervision.pdf}
    \par\vspace{3pt}
    \makebox[0.49\linewidth][c]{\footnotesize (a) Planning scene}\hfill
    \makebox[0.49\linewidth][c]{\footnotesize (b) Spacetime view}
    \caption{\textbf{Arrival-time-aware trajectory evaluation.} Green regions denote predicted occupancy. The dashed red candidate intersects occupancy at its arrival time, while the gold trajectory avoids it. Static constraints are omitted for clarity.}
    \label{fig:arrival_time_supervision}
\end{figure}

For trajectory position $\mathbf p(\tau)$ and robot-footprint offsets $\mathcal R$, the dynamic risk is
\begin{equation}
\rho_t(\mathbf p(\tau),\tau)=\max_{\mathbf r\in\mathcal R}O_t(\mathbf p(\tau)+\mathbf r,\tau).
\label{eq:footprint_risk}
\end{equation}
Over $K$ control steps, the objective balances navigation cost with cumulative exposure and peak dynamic risk:
\begin{equation}
\min_{\mathbf a_{0:K-1}} J_{\mathrm{nav}}(\xi)
+\lambda_{\mathrm{acc}}\sum_{k=0}^{K-1}\bar\rho_k(\xi)
+\lambda_{\mathrm{peak}}\rho_{\max}(\xi).
\label{eq:dynamic_cost}
\end{equation}
Here, $\mathbf a_{0:K-1}$ is the control sequence generating $\xi$, and $J_{\mathrm{nav}}$ includes goal, static, semantic, and control-regularity costs. The interval mean $\bar\rho_k$ and trajectory maximum $\rho_{\max}$ aggregate the arrival-time-aligned risk above, with nonnegative weights $\lambda_{\mathrm{acc}}$ and $\lambda_{\mathrm{peak}}$.

We extend MPPI~\cite{williams2018mppi} with time-indexed occupancy costs to form Dynamic-MPPI. Starting from an independently specified robot velocity and a relative 2D goal, Dynamic-MPPI searches for efficient trajectories under robot-specific footprint, kinematic, and control constraints, balancing goal progress and motion regularity against static, semantic, and predicted dynamic risks. Each rollout is checked against future occupancy at its corresponding arrival times, including intermediate states between output poses, and only collision-free solutions are retained as supervision $\xi_t^{\mathrm{sup}}$ and resampled as $N$ time-indexed states, including the initial state.

\setcounter{topnumber}{1}
\begin{table}[t]
\centering
\caption{Diversity of the policy-learning dataset, aggregated across training, validation, and test partitions.}
\label{tab:diversity}
\footnotesize
\renewcommand{\arraystretch}{1.15}
\begin{tabularx}{\columnwidth}{@{}p{0.25\columnwidth}Y@{}}
\toprule
Dimension & Details \\
\midrule
\multicolumn{2}{@{}l}{\textbf{Visual observations}}\\
Data scale & 31.41\,h total\\
Video sources & YouTube and Wikimedia Commons\\
Locations & $\geq22$ cities/towns\\
Scene types & Roadside, commercial and residential sidewalks; pedestrian streets; bridge walkways\\
Weather & Clear, overcast, rain, snow, post-rain \\
Illumination & Day, night, and transitional lighting\\
\midrule
\multicolumn{2}{@{}l}{\textbf{Trajectory supervision}}\\
Trajectory count & 1.376 million\\
Goal conditions & 4 goals per sampled observation, 4$\sim$8\,m, -60$^\circ$$\sim$60$^\circ$\\
Initial velocity & Six $(v_0,\omega_0)$ pairs: $(0,0)$, $(0.4,0)$, $(0.8,0)$, $(1.2,0)$, $(0.8,-0.3)$, $(0.8,0.3)$; units: m/s, rad/s\\
Temporal targets & 5\,s; 51 time-indexed states at 0.1\,s intervals\\
\bottomrule
\end{tabularx}
\par\vspace{10pt}
\addtocounter{table}{1}
\begin{minipage}[t]{\columnwidth}
\caption{Simulation inputs for methods. All methods use field-of-view filtering and static-map memory. Oracle provides a reference.}
\label{tab:simulation_inputs}
\centering\small
\begin{NiceTabular*}{\columnwidth}{@{\extracolsep{\fill}}lll@{}}
\CodeBefore
\rectanglecolor[HTML]{F0F8FF}{2-1}{2-3}
\Body
\toprule
Method & Perception source & Motion model\\
\midrule
\SystemName{} & RGB observations & Constant velocity\\
Static-GT & Simulator ground truth & Stationary\\
Oracle & Simulator ground truth & True future motion\\
\bottomrule
\end{NiceTabular*}
\end{minipage}
\addtocounter{table}{-2}
\end{table}

\begin{table}[t]
\begin{minipage}[t]{\columnwidth}
\caption{Trajectory supervision quality on real-world RGB videos over a 5-s horizon.}
\label{tab:offline_quality}
\centering\footnotesize
\begin{NiceTabular*}{\columnwidth}{@{\extracolsep{\fill}}lrrr@{}}
\CodeBefore
\rectanglecolor[HTML]{F0F8FF}{4-1}{4-4}
\rectanglecolor[HTML]{F0F8FF}{7-1}{7-4}
\Body
\toprule
Supervision & Safe (\%) $\uparrow$
& Progress (m) $\uparrow$
& Risk (risk$\cdot$s) $\downarrow$\\
\midrule
\multicolumn{4}{@{}l}{All scenes ($n=362,592$ pairs)}\\
Spatial-only & 86.45 & \textbf{4.376} & 0.291\\
\SystemName{} & \textbf{93.82} & 4.311 & \textbf{0.190}\\
\midrule
\multicolumn{4}{@{}l}{High occupancy change ($n=72,528$ pairs)}\\
Spatial-only & 56.99 & \textbf{4.264} & 1.048\\
\SystemName{} & \textbf{83.47} & 3.892 & \textbf{0.654}\\
\bottomrule
\end{NiceTabular*}
\end{minipage}
\par\vspace{10pt}

\begin{minipage}[t]{\columnwidth}
\centering
\includegraphics[width=\linewidth]{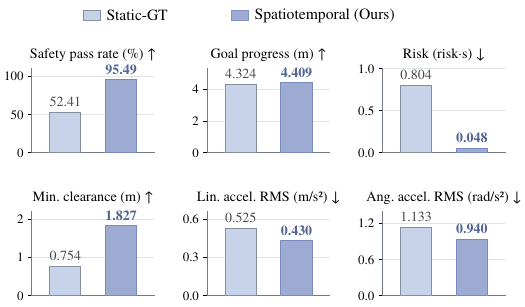}
\begingroup
\makeatletter\def\@captype{figure}\makeatother
\caption{Trajectory quality evaluated using simulation ground truth.}
\label{fig:simulation_quality}
\endgroup
\end{minipage}

\addtocounter{table}{1}
\end{table}

\subsection{Motion-Aware Visual Navigation Policy}
\label{sec:policy_learning}
The visual policy learns to predict navigation trajectories from causal RGB observations, conditioned on a navigation goal and the robot's current velocity. A shared DINOv2 encoder~\cite{oquab2024dinov2} extracts visual features $\mathbf F_i$ from each frame, augmented with spatial positional embeddings.

For each prediction step $k$, a trajectory query encodes the goal, current robot velocity, and prediction time. To focus temporal integration on information relevant to navigation, the decoder first extracts trajectory-conditioned spatial evidence from each frame, then relates this evidence across the observation history. After self-attention among trajectory queries, each layer performs
\begin{equation}
\begin{array}{@{}l@{\;}l@{}}
\mathbf e_{k,i}
&\displaystyle = \operatorname{CrossAttn}_{s}
   (\widetilde{\mathbf u}_k,\mathbf F_i,\mathbf F_i),\\
\mathbf z_k
&\displaystyle = \Big[
   \operatorname{SelfAttn}_{t}
   \big((\mathbf e_{k,i}+\phi(\delta_i))_{i=0}^{L}\big)
   \Big]_{L}.
\end{array}
\label{eq:factorized}
\end{equation}
where $\widetilde{\mathbf u}_k$ denotes the updated query and $\phi(\delta_i)$ embeds the observation time relative to $t$, with $\delta_i\leq0$ and \mbox{$\delta_L=0$}. Spatial cross-attention selects visual evidence for each prediction step, while temporal self-attention integrates it into a history-conditioned representation, read at the current-frame position $[\cdot]_L$. Standard residual, normalization, and feed-forward operations are omitted for clarity. Separate pose and velocity heads map the final representations to planar position, heading, and forward speed, forming the time-indexed state trajectory defined in Sec.~\ref{sec:problem}.

The policy learns to reproduce the reference trajectories in both pose and velocity by minimizing
\begin{equation}
\mathcal L_{\mathrm{sup}}=\mathcal L_{\mathrm{pose}}+\mathcal L_v,
\label{eq:policy_loss}
\end{equation}
where $\mathcal L_{\mathrm{pose}}$ and $\mathcal L_v$ measure the mean squared pose and velocity errors at corresponding time steps. This time-aligned supervision allows the policy to learn both the route and traversal speed. At deployment, the policy requires no offline map or planner.

\endgroup
\begingroup\let\FloatBarrier\relax
\section{EXPERIMENTS}
\label{sec:experiments}
\endgroup
We evaluate trajectory quality, closed-loop planning, and policy performance as training data scales. The main real-world comparison reports 60 trials in crossing and two-pedestrian interactions, measuring task completion, goal progress, and recorded path length without the offline planner.

\subsection{Experimental Setup}
\label{sec:experimental_setup}

\paragraph{Data Diversity}
\label{sec:data_diversity}
The policy-learning corpus totals 31.41\,h, with approximately 1.376 million generated trajectory records. Table~\ref{tab:diversity} summarizes the videos' coverage across locations, outdoor scene types, weather, and illumination.

Each sampled video observation is paired with four goals and six initial-velocity conditions, providing alternative navigation targets within the same scene independently of the recorded camera motion. To broaden the visual distribution and support generalization, we further draw on the wide availability of action-free RGB videos to cover diverse weather, lighting, and outdoor scenes. The resulting dataset combines varied navigation conditions with diverse visual observations.

\begin{figure*}[!t]
\centering
\includegraphics[width=0.95\textwidth,trim={0bp 60bp 0bp 0bp},clip]{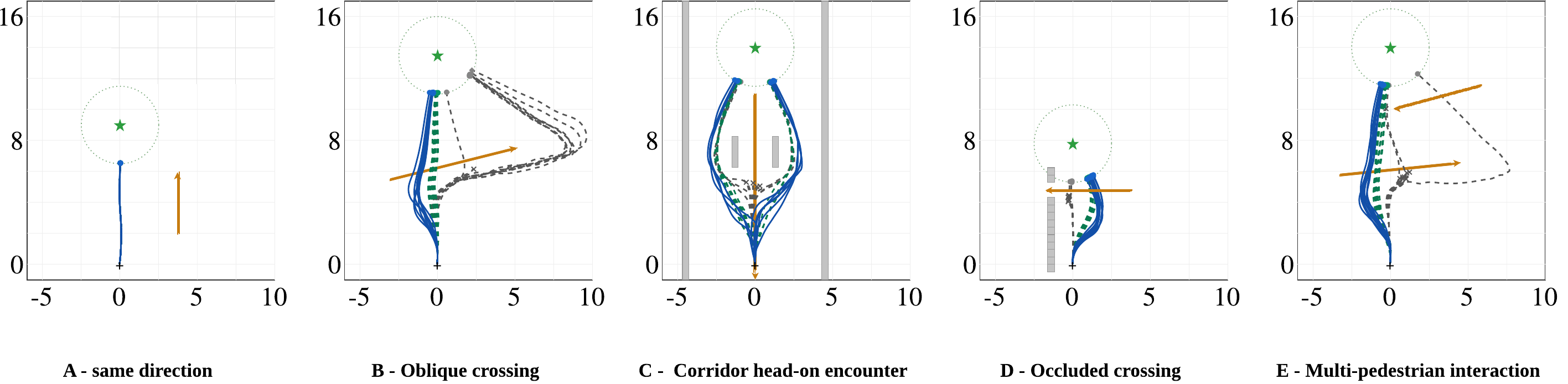}
\par\vspace{3pt}
\begin{minipage}{0.95\textwidth}
\begin{minipage}[t]{0.18\textwidth}\centering\footnotesize \mbox{(A) Same direction}\end{minipage}
\hfill
\begin{minipage}[t]{0.18\textwidth}\centering\footnotesize \mbox{(B) Oblique crossing}\end{minipage}
\hfill
\begin{minipage}[t]{0.18\textwidth}\centering\footnotesize \mbox{(C) Head-on encounter}\end{minipage}
\hfill
\begin{minipage}[t]{0.18\textwidth}\centering\footnotesize \mbox{(D) Occluded crossing}\end{minipage}
\hfill
\begin{minipage}[t]{0.18\textwidth}\centering\footnotesize \mbox{(E) Multi-pedestrian}\end{minipage}
\end{minipage}
\caption{\textbf{Planar trajectories in scenes A--E.} Blue: \SystemName{}; dashed gray: Static-GT; dashed green: Oracle; orange: pedestrians.}
\label{fig:rq2_scenes}
\par
\begingroup
\makeatletter\def\@captype{table}\makeatother
\caption{Navigation performance of the Nova Carter wheeled platform across five scenes.}
\label{tab:planner_intervention}
\centering
\footnotesize
\setlength{\tabcolsep}{1.1pt}
\renewcommand{\arraystretch}{1.12}
\begin{NiceTabular*}{\textwidth}{@{\extracolsep{\fill}}c*{16}{c}@{}}
\CodeBefore
    \rectanglecolor[HTML]{F0F8FF}{3-3}{8-3}
    \rectanglecolor[HTML]{F0F8FF}{3-6}{8-6}
    \rectanglecolor[HTML]{F0F8FF}{3-9}{8-9}
    \rectanglecolor[HTML]{F0F8FF}{3-12}{8-12}
    \rectanglecolor[HTML]{F0F8FF}{3-15}{8-15}
\Body
\toprule
\multirow{2}{*}{Scene} & \multicolumn{3}{c}{\shortstack{Collision-free arrival (\%) $\uparrow$}} & \multicolumn{3}{c}{\shortstack{Static collision (\%) $\downarrow$}} & \multicolumn{3}{c}{\shortstack{Arrival time (s) $\downarrow$}} & \multicolumn{3}{c}{\shortstack{Clearance Q10 (m) $\uparrow$}} & \multicolumn{3}{c}{Guard stops $\downarrow$} & \shortstack{Anticipation proxy (s)} \\
\cmidrule(lr){2-4}\cmidrule(lr){5-7}\cmidrule(lr){8-10}\cmidrule(lr){11-13}\cmidrule(lr){14-16}\cmidrule(l){17-17}
 & Static-GT & \textbf{Ours} & Oracle & Static-GT & \textbf{Ours} & Oracle & Static-GT & \textbf{Ours} & Oracle & Static-GT & \textbf{Ours} & Oracle & Static-GT & \textbf{Ours} & Oracle & Mean ($n$) \\
\midrule
A & \textbf{100} & \textbf{100} & 100 & \textbf{0} & \textbf{0} & 0 & \textbf{6.40} & \textbf{6.40} & 6.40 & \textbf{3.143} & \textbf{3.143} & 3.143 & \textbf{0} & \textbf{0} & 0 & -- (0) \\
B & 70 & \textbf{100} & 100 & 20 & \textbf{0} & 0 & 24.51 & \textbf{10.78} & 10.31 & 0.253 & \textbf{1.524} & 0.667 & 1 & \textbf{0} & 0 & 0.23 (10) \\
C & 60 & \textbf{100} & 100 & \textbf{0} & \textbf{0} & 0 & \textbf{12.78} & 12.99 & 11.78 & 0.002 & \textbf{1.292} & 1.186 & 4 & \textbf{0} & 0 & 1.23 (9) \\
D & 30 & \textbf{100} & 100 & \textbf{0} & \textbf{0} & 0 & 8.57 & \textbf{6.60} & 5.93 & 0.003 & \textbf{1.257} & 0.601 & 7 & \textbf{0} & 0 & 3.43 (3) \\
E & 20 & \textbf{100} & 100 & \textbf{0} & \textbf{0} & 0 & 21.80 & \textbf{11.33} & 10.91 & 0.001 & \textbf{1.193} & 0.612 & 8 & \textbf{0} & 0 & 2.38 (10) \\
\bottomrule
\end{NiceTabular*}
\par\vspace{3pt}
{\footnotesize Static-GT: fixed simulator occupancy; Ours: RGB-derived predicted occupancy at trajectory arrival times; Oracle: true future motion. MPPI settings are shared. Bold compares Static-GT and Ours, including ties. Each method runs 10 trials per scene; guard stops count as failures. Proxy: paired lateral-onset time difference (Static-GT minus Ours), using offset $>0.20$ m for $\geq0.3$ s from 1 s after release; $n$: valid pairs. Arrival time averages successful runs.}

\par
\endgroup
\end{figure*}
\setcounter{topnumber}{1}
\begin{figure}[t]
\centering
\begin{minipage}[t]{0.48\columnwidth}
\centering
\includegraphics[width=\linewidth]{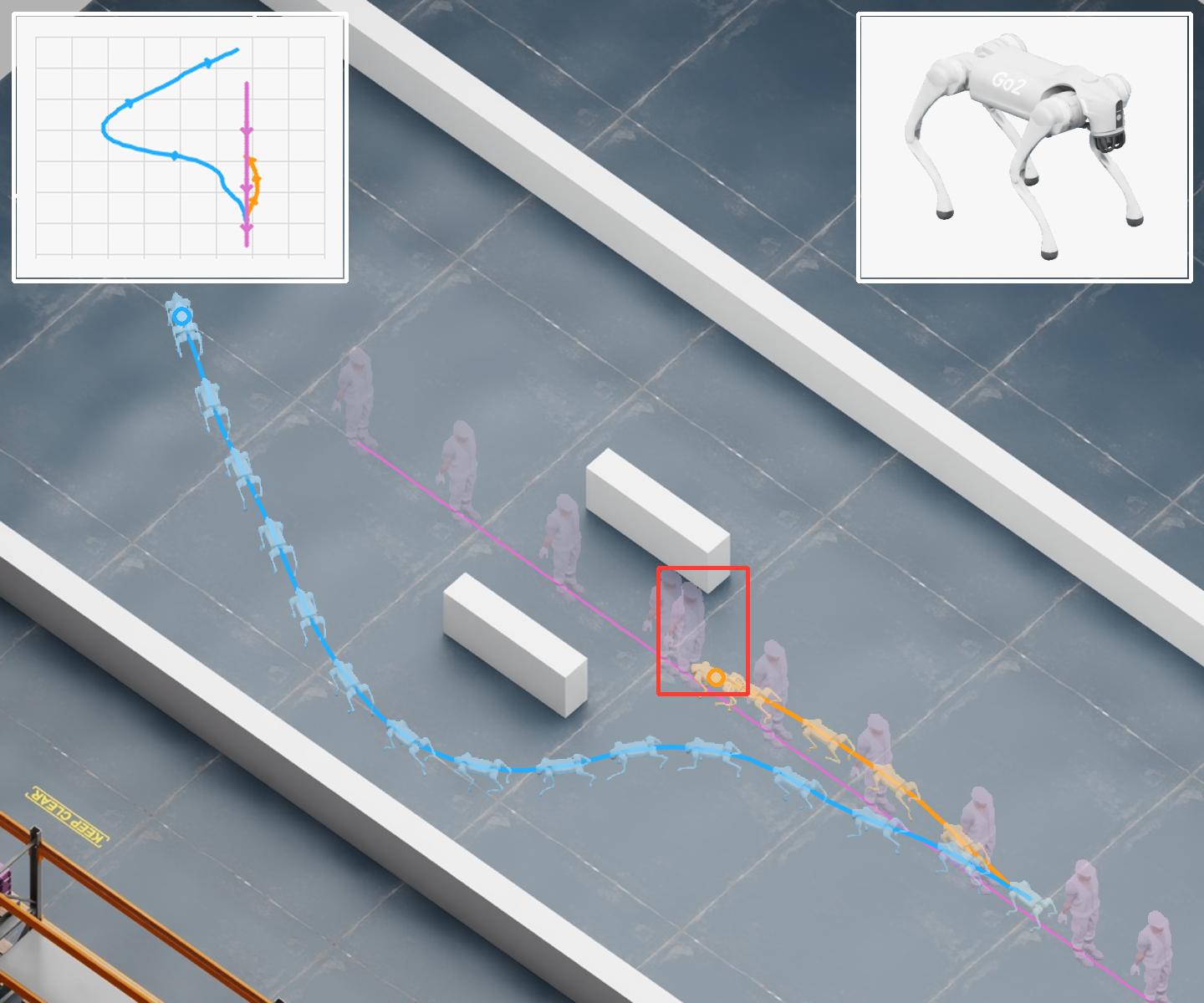}
\par\vspace{3pt}
{\footnotesize (a) Go2: scene C}
\end{minipage}
\hfill
\begin{minipage}[t]{0.48\columnwidth}
\centering
\includegraphics[width=\linewidth]{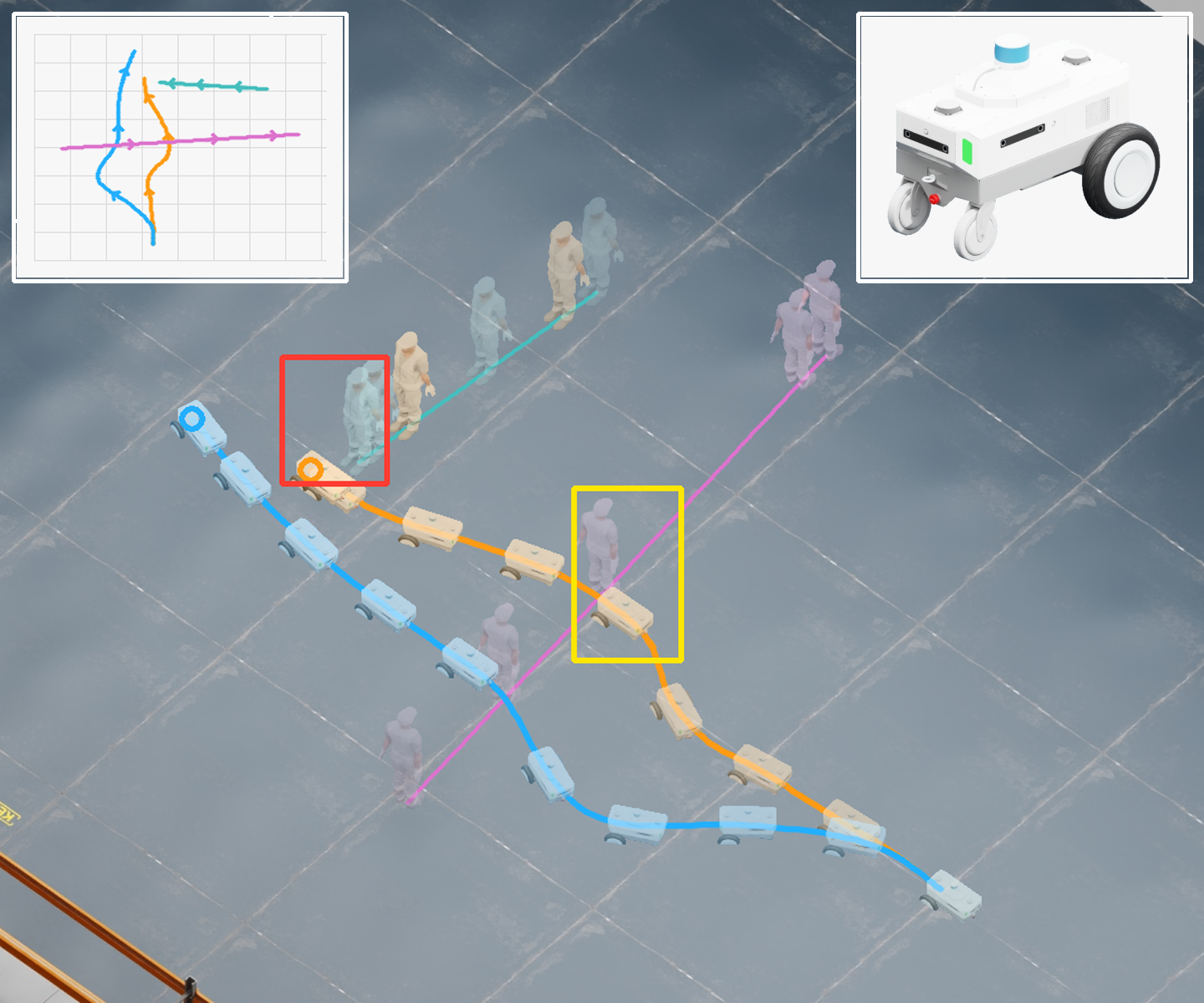}
\par\vspace{3pt}
{\footnotesize (b) Nova Carter: scene E}
\end{minipage}
\caption{Cross-embodiment planner simulations: (a) Go2, scene C;
(b) Nova Carter, scene E. \textbf{Orange}: Static-GT;
\textbf{blue}: \SystemName{}; \textbf{purple/teal}: pedestrians.
\textbf{Yellow/red boxes} mark blockage stops and pedestrian-contact
protective stops, respectively. Insets show planar trajectories.
Table~\ref{tab:planner_intervention} reports Nova Carter results.}
\label{fig:go2_scenes}
\end{figure}
\begin{figure}[t]
\centering
\includegraphics[width=0.80\linewidth]{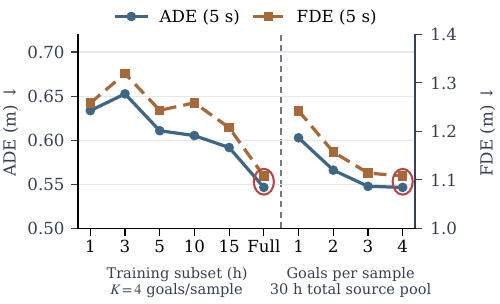}
\caption{Policy prediction error versus video duration and goals per observation. Full uses all 23.3\,h of training video; red circles mark the shared Full/four-goal result.}
\label{fig:scaling}
\end{figure}

\paragraph{Supervision and training}
Video observations are sampled at 1\,Hz to generate 5-s reference trajectories. Each policy example pairs a causal RGB history with the corresponding reference trajectory under the sampled conditions. Supervision variants share the visual observations, policy architecture, loss, and optimizer; only the offline target source changes.

\paragraph{Data splits}
The corpus is split by original video identity with a target training/validation/test ratio of 80/10/10. All samples from one source remain in the same partition, and supervision variants share these assignments.

\paragraph{Baseline selection}
Spatial-only supervision uses current occupancy without motion prediction. Its simulation planner, denoted Static-GT, holds simulator ground-truth occupancy fixed over the planning horizon. The real-world Spatial-only policy is trained on trajectories generated from RGB-derived occupancy. These baselines isolate the benefit of future occupancy for trajectory supervision and navigation.

\subsection{Trajectory Supervision Quality}
\label{sec:offline_quality}

We assess trajectory supervision quality through two complementary evaluations: real-world RGB videos using a shared recovered map, and simulation using static geometry and pedestrian motion as ground truth. Both compare trajectories generated with spatial-only and spatiotemporal occupancy using the same MPPI planner, examining safety and goal progress, with control smoothness assessed in simulation.

\paragraph{Real-world RGB video evaluation}
We evaluate paired 5-s trajectories from 678 videos against the same \SystemName{} static and future safety fields. Table~\ref{tab:offline_quality} reports model-map safety pass rate, cumulative dynamic risk, and goal progress. The high-occupancy-change subset comprises sampled observations in the top 20\% of positive occupancy-change scores within each source domain; the score includes uncertainty-induced changes.

As shown in Table~\ref{tab:offline_quality}, \SystemName{} produces trajectories with higher safety pass rates and lower predicted dynamic risk while maintaining comparable overall goal progress. The safety advantage is more pronounced in scenes with high predicted occupancy change, indicating the value of accounting for evolving occupancy during trajectory generation. Although goal progress decreases in these scenes, the generated trajectories retain effective advancement toward the goal while reducing exposure to predicted obstacles.

\paragraph{Simulation ground-truth evaluation}
We evaluate 2,793 Static-GT and 2,446 Spatiotemporal candidates covering the full 5-s horizon from 50 simulation episodes per method in scenes A--E, without extrapolating shorter candidates or filtering by the planner's acceptance decision. We check robot-footprint collisions and dynamic risk against static geometry and ground-truth pedestrian motion over the horizon, averaging within episodes and then equally across episodes. Clearance is each candidate's minimum over the horizon, and acceleration RMS measures changes within its control sequence. Figure~\ref{fig:simulation_quality} summarizes the results.

\SystemName{} increases geometric safety pass rate from 52.41\% to 95.49\%, with lower risk, greater clearance, and comparable mean goal progress. Reduced linear and angular acceleration RMS further indicates smoother planned controls. Together, these results show that spatiotemporal occupancy supports safer trajectory generation while preserving effective goal progress and producing smoother control sequences, providing evidence of its utility for planning in dynamic scenes.

\subsection{Closed-Loop Planner Evaluation in Simulation}
\label{sec:rq2}

We evaluate closed-loop navigation in NVIDIA Isaac Sim 5.0. As summarized in Table~\ref{tab:simulation_inputs}, \SystemName{} uses RGB-derived geometry and motion, Static-GT uses ground-truth occupancy held fixed over the planning horizon, and Oracle uses true future motion. All methods share the same MPPI settings.

Quantitative evaluation uses the Nova Carter wheeled robot across five scenarios: same-direction motion, crossing, head-on encounters, occluded crossing, and multi-pedestrian interactions in Fig.~\ref{fig:rq2_scenes}. Additional experiments with the Unitree Go2 quadruped in scenes C and E examine applicability across robot platforms in Fig.~\ref{fig:go2_scenes}.
Paired trials share perturbations to pedestrian positions and speeds. The planning horizon is 5\,s, and success requires reaching within 2.5\,m of the goal within 30\,s. Clearance Q10 denotes the tenth percentile of per-trial minimum robot--pedestrian footprint separation.

Table~\ref{tab:planner_intervention} shows that \SystemName{} improves collision-free completion and reduces protective stops relative to Static-GT. Across all scenarios, the proposed methods perform similarly in the same-direction scenario A, while the advantage of predictive occupancy is more pronounced in scenes involving more complex dynamic interactions. This pattern supports the value of accounting for future obstacle motion when current occupancy alone is insufficient for navigation.

The improvement in completion is accompanied by greater clearance in these interactions, indicating that successful navigation does not come at the expense of closer pedestrian encounters. Earlier lateral adjustment among pairs with both onsets observed, together with the avoidance routes in Fig.~\ref{fig:rq2_scenes}, is consistent with anticipatory avoidance. The execution examples in Fig.~\ref{fig:go2_scenes} further support the applicability of the data engine to both wheeled and quadrupedal platforms in the tested settings.

\subsection{Policy Learning with Data-Engine Supervision}
\label{sec:scaling}
We evaluate the benefits of data-engine supervision for policy learning along the two dimensions of diversity introduced above. The first experiment adds more video to expand visual coverage. The second increases the number of goals per observation to enrich trajectory diversity. Both sweeps use the same policy architecture and
a fixed source-disjoint test set. Figure~\ref{fig:scaling} reports average displacement error, ADE, over 5\,s and final displacement error, FDE, at the endpoint.

\paragraph{More source video with four goals}
We use a 30.0\,h source-video pool with fixed training, validation, and test splits of 23.335, 3.047, and 3.634\,h, respectively. From the training split, we select subsets of approximately 1, 3, 5, 10, and 15\,h, and use the complete training split as the largest setting, denoted as Full. Validation and test samples remain unchanged. With four goals per observation, increasing training-source duration leads to an overall reduction in ADE and FDE, as shown in Fig.~\ref{fig:scaling}. This trend supports the benefit of broader visual coverage for trajectory prediction.

\paragraph{More goals with fixed training observations}
With training observations fixed, we vary the number of goals per observation from one to four. The four-goal setting shares the Full result from the duration sweep, marked by red circles in Fig.~\ref{fig:scaling}. Increasing the goal count reduces both ADE and FDE, indicating that additional goal-conditioned targets from the same visual observations improve policy trajectory prediction.
\subsection{Real-World Closed-Loop Policy Evaluation}
\label{sec:rq3}
We compare policies trained with Spatial-only and \SystemName{} supervision in crossing and oncoming interactions (two pedestrians in the latter), with 15 trials per policy per setting (60 reported trials). Both policies are trained solely on RGB-derived trajectory supervision and deployed without real-world fine-tuning or the offline planner.

We use an AgileX UMR equipped with a RealSense D435i camera, a Livox MID-360 LiDAR, and a Jetson Orin NX. Causal RGB processing and policy inference run onboard. A controller tracks the predicted path using LiDAR--inertial odometry, which also supports temporal alignment.

\begin{table}[!t]
\centering
\caption{Real-world closed-loop navigation results.}
\label{tab:realworld_policy}
\footnotesize
\setlength{\tabcolsep}{3pt}
\renewcommand{\arraystretch}{1.15}
\begin{NiceTabular*}{\columnwidth}{@{\extracolsep{\fill}}llccc@{}}
\CodeBefore
\rectanglecolor[HTML]{F0F8FF}{3-2}{3-5}
\rectanglecolor[HTML]{F0F8FF}{5-2}{5-5}
\Body
\toprule
Scenario & Policy & GRR $\uparrow$ & NGP $\uparrow$
& NPL (est.) $\downarrow$\\
\midrule
\multirow{2}{*}{Crossing}
& Spatial-only & 8/15 & 0.768 & 1.083\\
& \SystemName{} & \textbf{13/15} & \textbf{0.840}
& \textbf{0.963}\\
\addlinespace[4pt]
\multirow{2}{*}{Oncoming}
& Spatial-only & 9/15 & 0.829 & \textbf{0.981}\\
& \SystemName{} & \textbf{14/15} & \textbf{0.855}
& 1.006\\
\bottomrule
\end{NiceTabular*}
\par\vspace{3pt}
\begin{minipage}{\columnwidth}
\footnotesize
GRR (goal-reaching rate): successful/total trials;
success requires operator-confirmed goal reaching without
collision or manual takeover.
NGP (normalized goal progress): goal-distance reduction
divided by initial goal distance.
NPL (normalized path length): recorded path length divided
by initial goal distance, estimated for successful trials only.
Means exclude missing records.
\end{minipage}
\end{table}

\begin{figure}[!t]
\centering
\begin{minipage}[t]{0.48\columnwidth}
\centering
\includegraphics[width=\linewidth,trim={240bp 0bp 0bp 0bp},clip]{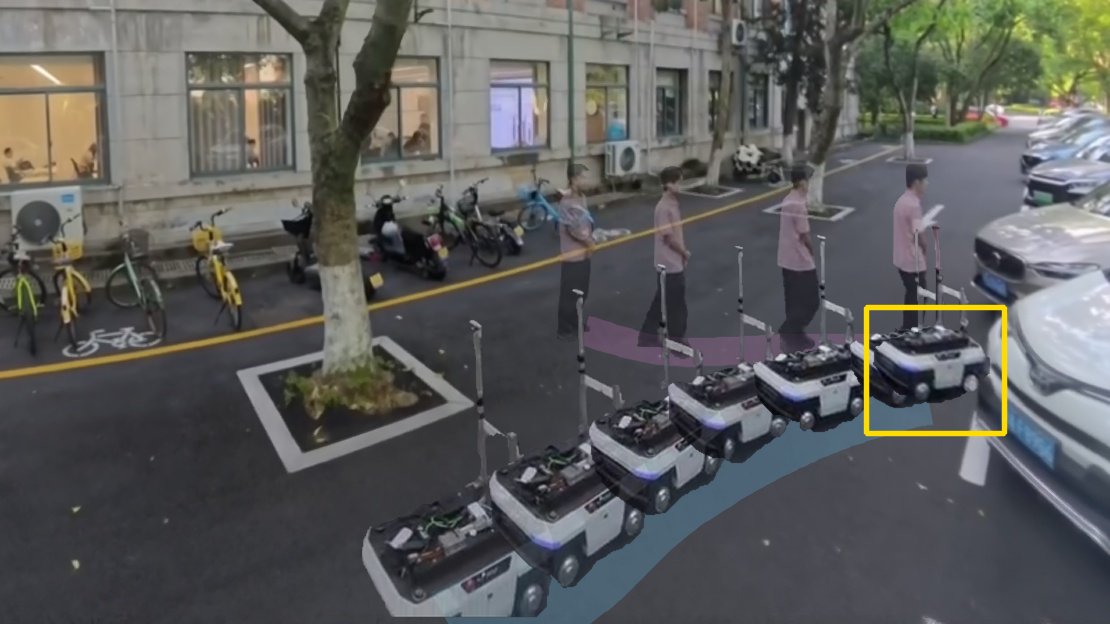}
\par\vspace{3pt}
{\footnotesize (a) Spatial-only}
\end{minipage}\hfill
\begin{minipage}[t]{0.48\columnwidth}
\centering
\includegraphics[width=\linewidth,trim={240bp 0bp 0bp 0bp},clip]{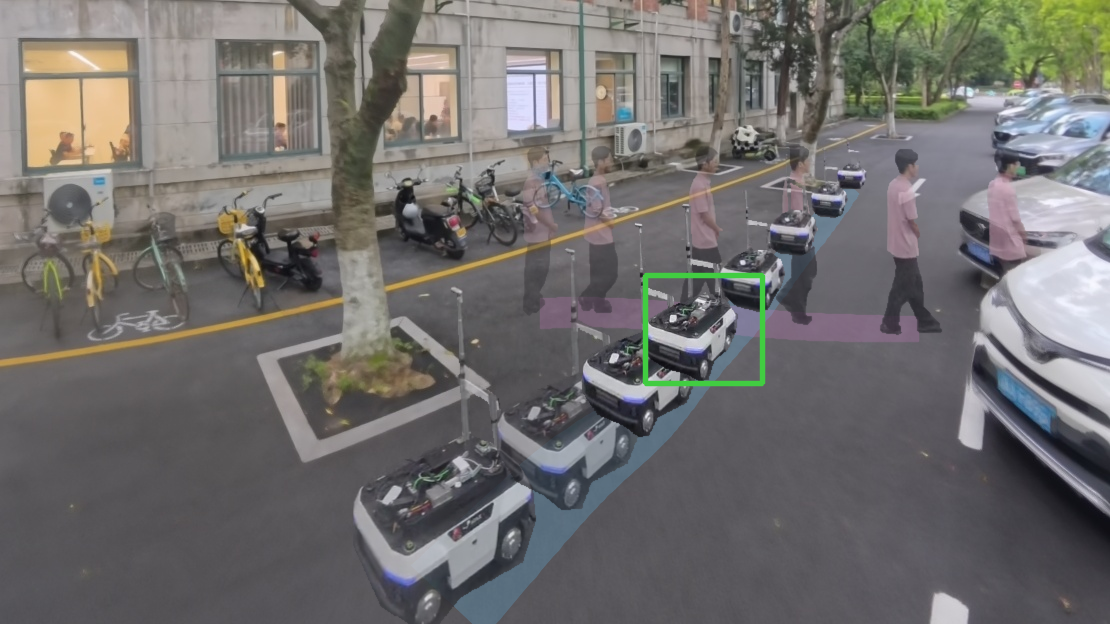}
\par\vspace{3pt}
{\footnotesize (b) \SystemName{}}
\end{minipage}
\caption{Real-world policy executions during pedestrian crossing: (a) Spatial-only; (b) \SystemName{}. The yellow box marks where Spatial-only is obstructed by the pedestrian and responds by slowing down and turning; the green box marks where \SystemName{} successfully avoids the pedestrian.}
\label{fig:realworld_crossing}
\end{figure}

Table~\ref{tab:realworld_policy} shows that \SystemName{} supervision improves GRR by 33.3 percentage points in both
settings, yielding five additional successful trials per setting, alongside higher mean NGP. Together, these results support the transfer of the data engine's spatiotemporal supervision benefits from offline trajectory generation to closed-loop policy execution. Without real-world fine-tuning or access to the offline planner, the policy retains these benefits in the tested real-world interactions, supporting transfer from video-derived supervision to physical deployment. Figure~\ref{fig:realworld_crossing} illustrates a corresponding behavioral difference: Spatial-only slows and turns when obstructed, whereas \SystemName{} navigates around the pedestrian toward the goal. Estimated NPL is lower in crossing but slightly higher in oncoming interactions; given the incomplete path records and differing successful-trial sets, it does not establish a consistent path-efficiency advantage.

\begingroup
\let\FloatBarrier\relax
\section{CONCLUSION}
\label{sec:conclusion}
We presented \SystemName{}, a data engine that converts action-free RGB videos into navigation supervision beyond
recorded camera paths. Video-derived geometry and motion support arrival-time-aware planning for multiple goals and
initial velocities. The resulting trajectories supervise a causal visual policy that predicts poses and speeds without
the offline map or planner at deployment.

Experiments show improved trajectory safety and closed-loop planning performance in the tested settings. More source video and more goals per observation improve policy prediction, while physical-robot trials show higher completion and goal progress in crossing and oncoming interactions without real-world fine-tuning. Together, these results support
transferring the benefits of video-derived supervision to physical navigation. Future work will expand the video-derived supervision to more diverse pedestrian interactions and investigate its benefits for long-horizon closed-loop navigation.

\endgroup

  \begingroup
  \let\FloatBarrier\relax
  \setlength{\emergencystretch}{1em}
  \providecommand{\BIBentryALTinterwordspacing}{%
    \spaceskip=\fontdimen2\font plus \BIBentryALTinterwordstretchfactor\fontdimen3\font
      minus 1.1\fontdimen4\font\relax}
  \bibliographystyle{IEEEtran}
  \bibliography{bibliography/references}
  \endgroup

\end{document}